\pdfoutput=1
\documentclass{article}

\usepackage{arxiv}
\usepackage[utf8]{inputenc}
\usepackage[T1]{fontenc}
\usepackage{amsmath}
\usepackage{newtxtext,newtxmath}
\usepackage{graphicx}
\usepackage{booktabs}
\usepackage{array}
\usepackage[labelfont=bf,labelsep=period,font=small]{caption}
\usepackage{microtype}
\usepackage{url}
\usepackage[colorlinks=true,linkcolor=blue!50!black,citecolor=blue!50!black,urlcolor=blue!50!black]{hyperref}

\newcommand{\pl}{\ensuremath{+}}
\newcommand{\mi}{\ensuremath{-}}
\newcommand{\twoline}[2]{\begin{tabular}[c]{@{}c@{}}#1\\#2\end{tabular}}

\title{Flow-matching Augmentation for Class-imbalanced ECG Classification on PTB-XL}
\renewcommand{\shorttitle}{Flow-matching Augmentation for Class-imbalanced ECG Classification}
\date{}

\newcommand{\orcidlink}[2]{\href{https://orcid.org/#1}{\includegraphics[scale=0.06]{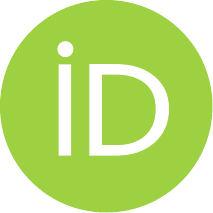}\hspace{1mm}\textbf{#2}}}

\author{%
  \orcidlink{0009-0002-3230-5979}{Vitalii Bondar}\textsuperscript{1}
  \qquad
  \orcidlink{0000-0003-2039-2841}{Vira Babenko}\textsuperscript{1}
  \qquad
  \orcidlink{0000-0002-1596-4123}{Artem Lavdanskyi}\textsuperscript{1} \\
  \orcidlink{0009-0004-6096-5725}{Yurii Korobeinyk}\textsuperscript{1}
  \qquad
  \orcidlink{0000-0003-4472-9234}{Serhii Semenov}\textsuperscript{2} \\[1.5ex]
  \normalfont\textsuperscript{1}Cherkasy State Technological University, Cherkasy, Ukraine \\
  \normalfont\textsuperscript{2}University of the National Education Commission, Poland \\
  \normalfont\texttt{v.bondar@chdtu.edu.ua}
}

\renewcommand{\undertitle}{A Preprint\thanks{This is a preprint. The paper will be published in the proceedings of the 8th International Conference
  ``Information Technology for Education, Science, and Technics'' (ITEST 2026), Springer.}}

\hypersetup{
  pdftitle={Flow-matching Augmentation for Class-imbalanced ECG Classification on PTB-XL},
  pdfauthor={Vitalii Bondar, Vira Babenko, Artem Lavdanskyi, Yurii Korobeinyk, Serhii Semenov},
  pdfkeywords={Electrocardiogram, Flow Matching, Synthetic Data, Data Augmentation, Class Imbalance, PTB-XL, Multi-Label Classification}
}

\begin{document}
\maketitle

\begin{abstract}
The present study evaluates whether synthetic 12-lead ECG signals produced by a flow-matching generator improve multi-label classification on PTB-XL when added to the real training records. Across three reference convolutional architectures and their soft-vote ensemble, augmentation with 20~000 balanced synthetic samples raises ensemble macro-AUC from 0.9387 to 0.9502 on the diagnostic task and from 0.9317 to 0.9422 on the all-codes task, while the form and rhythm tasks remain unchanged. Two ablations are reported. An equal-volume empirical-distribution variant identifies inverse-frequency label sampling as the dominant contributor on the all-codes task. A minority-oversampling control, in which real PTB-XL records are duplicated under identical inverse-frequency weighting, reduces macro-AUC by 1.5 to 3.7 points on every task, whereas the flow-matching variant exceeds it by 0.018 to 0.036 macro-AUC (paired bootstrap, p~$\le$~0.001 on each task). This contrast indicates that the observed gain depends on the morphological variation of newly synthesized signals, not on label rebalancing alone.
\end{abstract}


\section{Introduction}\label{sec:intro}

The electrocardiogram (ECG) is the principal non-invasive recording modality for cardiovascular diagnostics and remains the basis of first-pass screening in routine clinical practice~\cite{hong2020}. Deep neural networks trained on labelled ECG match or exceed expert readers on common findings in single-lead ambulatory monitoring~\cite{hannun2019} and in clinical 12-lead exams~\cite{ribeiro2020}. Public corpora, most prominently PTB-XL~\cite{wagner2020}, provide strong baselines and reproducible evaluation protocols~\cite{strodthoff2021}.

The class distribution of such corpora is highly imbalanced. In PTB-XL, sinus rhythm appears in 76.98~\% of training samples, whereas specific injury patterns such as posterior myocardial infarction occur in fewer than fifteen recordings. Models trained on these data tend to underperform on rare but clinically important conditions~\cite{johnson2019}. Synthetic data augmentation is one established remedy, with prior work spanning adversarial networks~\cite{fridadar2018,goodfellow2014}, denoising diffusion~\cite{ho2020,song2021}, and continuous normalising flows~\cite{chen2018}. Flow matching~\cite{lipman2023,tong2024} is a more recent training objective that allows sampling with an order of magnitude fewer integration steps than diffusion, which makes the generation of large augmentation sets practical.

In prior work we presented FlowECG, a flow-matching generator for 12-lead ECG conditioned on the 71 Standard Communications Protocol (SCP) diagnostic codes of PTB-XL~\cite{bondar2026flowecg}. The present study addresses a question left open by that paper: whether the signals produced by such a generator are useful as additional training data for downstream classifiers. The evaluation reported here adds confidence intervals on all AUC values by paired bootstrap resampling (1000 resamples of test fold 10, shared indices across all conditions), a pair of ablations that separate the contribution of label rebalancing from the contribution of signal-level variation, and a volume-scaling analysis over four synthetic-set sizes.

Formally, let \(D_r\) denote the real PTB-XL training set with class frequencies \(f_1,\dots,f_{71}\) spanning four orders of magnitude, and let \(g\) be a conditional generator trained on \(D_r\). The task is to construct a synthetic set \(D_s\) such that a classifier trained on \(D_r \cup D_s\) achieves a higher macro-averaged area under the receiver operating characteristic curve (AUC) on the held-out PTB-XL test fold than the same classifier trained on \(D_r\) alone. Two constraints are imposed. The label vectors used to condition \(g\) must remain clinically valid, in the sense that label combinations not observed in \(D_r\) are not introduced. No synthetic sample may enter the validation or test fold.

\section{Materials and Methods}\label{sec:methods}

The standard remedy for class imbalance in PTB-XL classification is oversampling, in which rare-class records are duplicated or weighted upward so that the classifier sees them more often during training~\cite{johnson2019}. The present work proposes instead to augment the training set with synthetic ECG recordings produced by FlowECG~\cite{bondar2026flowecg}, a flow-matching generator trained on the same training folds, with the rare-class emphasis applied at the generator's label-sampling step rather than to the real records. Training and evaluation follow the standard PTB-XL benchmark procedure~\cite{strodthoff2021}, with paired-bootstrap confidence intervals (CI) added on every reported macro-AUC.

\subsection{Generator}\label{sec:generator}

The generator is FlowECG~\cite{bondar2026flowecg}, a flow-matching model with a structured-state-space backbone~\cite{gu2022} trained on the eight training folds of PTB-XL. It produces 12-lead 10-second ECG at 100~Hz conditioned on a 71-class multi-hot label vector, by integrating a learned velocity field along the standard flow-matching interpolation schedule with 200 Euler steps. The present work treats the generator as a fixed component.

\subsection{Inverse-Frequency Label Sampling}\label{sec:sampling}

For each synthetic sample, a multi-hot label vector is drawn from the pool \(L\) of real PTB-XL training rows. Let \(f_c\) be the empirical frequency of class \(c\) in \(L\), and let \(y_{i,c}\in\{0,1\}\) indicate that class \(c\) is active in row \(i\). The sampling weight of row \(i\) is defined as
\begin{equation}
w_i = \max_c \left( y_{i,c} \cdot \frac{1}{\max(f_c, \varepsilon)} \right),
\label{eq:weight}
\end{equation}
equal to the inverse frequency of the rarest active code in the row \(i\). Rows are sampled with probability proportional to \(w_i\). Since labels are drawn from real PTB-XL co-occurrence rows rather than assembled independently, clinical patterns are retained. Under this weighting, sinus rhythm prevalence in the sampled label rows decreases from 76.98\% to 60.30\% and NORM (the normal-ECG diagnostic label) prevalence from 43.62\% to 12.35\%; the ten rarest classes rise from a median of 0.08\% to approximately 2\%, an average increase of 25x.

\subsection{Evaluation Protocol}\label{sec:protocol}

All classifiers were trained and evaluated within the PTB-XL benchmark framework~\cite{strodthoff2021}. Three architectures for one-dimensional signal approximation~\cite{fedorov2024} were used: XResNet-1D-101, ResNet-1D~\cite{wang2017}, and Inception-1D, together with their soft-vote ensemble. Each network was trained for 25 epochs with a one-cycle learning-rate schedule, batch size 128, and StandardScaler normalization fitted on the training fold only. The test metric is macro one-vs-rest AUC on fold 10. Six benchmark tasks were evaluated: exp0 (all 71 SCP codes), exp1 (diagnostic, 44 codes), exp1.1 (subdiagnostic, 23 codes), exp1.1.1 (superdiagnostic, 5 codes), exp2 (form, 19 codes), and exp3 (rhythm, 12 codes). Statistical significance was assessed by paired bootstrap resampling: 1~000 resample indices were drawn from the test fold once for the baseline condition and reused for every augmented condition, so that the per-resample AUC difference constitutes a valid paired sample. The 5th and 95th percentiles of this distribution define the 90~\% CI, and the fraction of resamples in which the augmented condition did not improve over the baseline is reported as a one-sided p-value against the null hypothesis \(H_0\colon \Delta \le 0\).

\section{Experiments}\label{sec:experiments}

Three experiments are reported: a primary augmentation with 20~000 balanced synthetic samples across the six benchmark tasks; two ablations isolating the label-sampling strategy and the augmentation source; and a volume-scaling sweep over four synthetic-set sizes. All conditions share the fold restriction and downstream training protocol of Section~\ref{sec:protocol}.

\subsection{Augmentation Protocol}\label{sec:augprotocol}

A set of 20~000 balanced samples was generated and appended to the 17~418 real PTB-XL training records of folds 1--8. The validation fold (fold 9, 2~183 records) and the test fold (fold 10, 2~198 records) remained pure original PTB-XL at all stages, with no synthetic recording entering either fold. The synthetic recordings were distributed uniformly across training folds 1--8.

\subsection{Ablation Conditions}\label{sec:ablations}

Two ablations are reported, each adding 20~000 samples to the real training folds. The first contrasts inverse-frequency label sampling against the empirical PTB-XL distribution under the same flow-matching generator. The second replaces the flow-matching generator with a minority-oversampling control that duplicates 20~000 real PTB-XL records under the same inverse-frequency row weighting; this control provides an instance of the classical class-imbalance remedy at the same volume and label distribution as the flow-matching balanced variant.

\subsection{Volume-Scaling Sweep}\label{sec:sweep}

To assess how the gain scales with synthetic volume, balanced sets of 5~000, 10~000, 20~000, and 40~000 samples were generated and evaluated under the identical fold restriction and training protocol. The empirical-distribution and minority-oversampling variants were additionally evaluated at the 20~000-sample volume as reference points.

\section{Results}\label{sec:results}

\subsection{Primary Augmentation}\label{sec:primary}

Table~\ref{tab:primary} reports macro-AUC for the 20~000-sample balanced augmentation variant on the soft-vote ensemble across all six benchmark tasks. Each AUC cell shows the point estimate on test fold 10, followed in brackets by the 90~\% paired-bootstrap CI (defined in Section~\ref{sec:protocol}). The \(\Delta\)~AUC column is the per-resample paired difference (augmented \(-\) baseline). The naïve baseline (class-prior predictor, AUC = 0.5 with zero variance under any resample) is excluded from the table.

\begin{table}[t]
\caption{Ensemble macro-AUC on PTB-XL test fold 10, 20~000-sample balanced augmentation.}
\label{tab:primary}
\centering
\small
\begin{tabular}{lcccc}
\toprule
Exp. & Task (n classes) & \twoline{Baseline AUC}{\textit{[90\% CI]}} & \twoline{Augmented AUC}{\textit{[90\% CI]}} & \twoline{\(\Delta\) AUC}{\textit{[90 \% CI]}} \\
\midrule
exp0     & All SCP         & 0.9317 & 0.9422 & \textbf{\pl0.0105} \\
         & (71)            & \textit{[0.9240, 0.9396]} & \textit{[0.9364, 0.9476]} & \textit{[\pl0.0050, \pl0.0156]} \\
\addlinespace
exp1     & Diagnostic      & 0.9387 & 0.9502 & \textbf{\pl0.0115} \\
         & (44)            & \textit{[0.9307, 0.9471]} & \textit{[0.9436, 0.9563]} & \textit{[\pl0.0058, \pl0.0167]} \\
\addlinespace
exp1.1   & Subdiagnostic   & 0.9308 & 0.9395 & \textbf{\pl0.0086} \\
         & (23)            & \textit{[0.9187, 0.9419]} & \textit{[0.9284, 0.9495]} & \textit{[\pl0.0048, \pl0.0126]} \\
\addlinespace
exp1.1.1 & Superdiagnostic & 0.9338 & 0.9355 & \textbf{\pl0.0017} \\
         & (5)             & \textit{[0.9280, 0.9393]} & \textit{[0.9300, 0.9407]} & \textit{[\mi0.0000, \pl0.0037]} \\
\addlinespace
exp2     & Form            & 0.9094 & 0.9110 & \textbf{\pl0.0016} \\
         & (19)            & \textit{[0.8985, 0.9210]} & \textit{[0.9009, 0.9212]} & \textit{[\mi0.0041, \pl0.0087]} \\
\addlinespace
exp3     & Rhythm          & 0.9611 & 0.9602 & \mi0.0009 \\
         & (12)            & \textit{[0.9499, 0.9710]} & \textit{[0.9479, 0.9703]} & \textit{[\mi0.0060, \pl0.0041]} \\
\bottomrule
\end{tabular}
\end{table}

Three of the six tasks show statistically significant ensemble improvements: the diagnostic task (\(\Delta = +0.0115\), p~$<$~0.001), the all-codes task (\(\Delta = +0.0105\), p~=~0.001), and the subdiagnostic task (\(\Delta = +0.0086\), p~=~0.001). The superdiagnostic task gives a borderline result (\(\Delta = +0.0017\), p~=~0.057). Form and rhythm show no significant ensemble change. The per-architecture results for XResNet-1D-101, ResNet-1D and Inception-1D are consistent in direction and magnitude on the diagnostic and all-codes tasks: each architecture yields a positive \(\Delta\) with the 90~\% CI excluding zero. On the rhythm task ResNet-1D shows a significant reduction (\(\Delta = -0.0125\) [\mi0.0198, \mi0.0054], p~=~0.998), an architecture-specific outcome addressed in Section~\ref{sec:discussion}.

\subsection{Ablations: Sampling Strategy and Augmentation Source}\label{sec:ablres}

Table~\ref{tab:ablations} reports the ensemble macro-AUC change of each variant relative to the real-only baseline on the six benchmark tasks. Each cell shows the per-resample paired \(\Delta\) macro-AUC (variant ensemble \(-\) baseline ensemble) on test fold 10, followed in brackets by the 90~\% paired-bootstrap CI (defined in Section~\ref{sec:protocol}).

\begin{table}[t]
\caption{Ensemble macro-AUC \(\Delta\) for the three augmentation variants, vs.\ the real-only baseline. 90~\% paired bootstrap CI on shared resample ids.}
\label{tab:ablations}
\centering
\small
\begin{tabular}{lcccc}
\toprule
Exp. & Task (n classes) & Flow balanced & Flow empirical & \twoline{Oversampling}{control} \\
\midrule
exp0     & All SCP         & \textbf{\pl0.0105} & \pl0.0017 & \mi0.0181 \\
         & (71)            & \textit{[\pl0.0050, \pl0.0156]} & \textit{[\mi0.0024, \pl0.0061]} & \textit{[\mi0.0268, \mi0.0098]} \\
\addlinespace
exp1     & Diagnostic      & \textbf{\pl0.0115} & \pl0.0082 & \mi0.0205 \\
         & (44)            & \textit{[\pl0.0058, \pl0.0167]} & \textit{[\pl0.0045, \pl0.0122]} & \textit{[\mi0.0317, \mi0.0103]} \\
\addlinespace
exp1.1   & Subdiagnostic   & \textbf{\pl0.0086} & \textbf{\pl0.0087} & \mi0.0149 \\
         & (23)            & \textit{[\pl0.0048, \pl0.0126]} & \textit{[\pl0.0044, \pl0.0128]} & \textit{[\mi0.0262, \mi0.0031]} \\
\addlinespace
exp1.1.1 & Superdiagnostic & \textbf{\pl0.0017} & \textbf{\pl0.0019} & \mi0.0158 \\
         & (5)             & \textit{[\mi0.0000, \pl0.0037]} & \textit{[\mi0.0001, \pl0.0038]} & \textit{[\mi0.0195, \mi0.0125]} \\
\addlinespace
exp2     & Form            & \textbf{\pl0.0016} & \mi0.0055 & \mi0.0260 \\
         & (19)            & \textit{[\mi0.0041, \pl0.0087]} & \textit{[\mi0.0106, \pl0.0001]} & \textit{[\mi0.0430, \mi0.0127]} \\
\addlinespace
exp3     & Rhythm          & \mi0.0009 & \mi0.0000 & \mi0.0367 \\
         & (12)            & \textit{[\mi0.0060, \pl0.0041]} & \textit{[\mi0.0044, \pl0.0050]} & \textit{[\mi0.0519, \mi0.0231]} \\
\bottomrule
\end{tabular}
\end{table}

\paragraph{Sampling strategy (flow balanced vs.\ flow empirical)}\mbox{}\\
On the all-codes task the empirical variant does not produce a statistically significant improvement (\(\Delta = +0.0017\), p~=~0.262), whereas the balanced variant yields \(\Delta = +0.0105\) (p~=~0.001). On the diagnostic task both variants are significant, with the balanced gain (\pl0.0115) exceeding the empirical gain (\pl0.0082). On the subdiagnostic task the two are comparable, and on form and rhythm neither produces a significant change. A paired bootstrap difference-of-deltas test confirms the contrast: \(\Delta_{\text{balanced}} - \Delta_{\text{empirical}}\) equals \pl0.0088 [\pl0.0042, \pl0.0136] on exp0 (p~$<$~0.001) and \pl0.0033 [\pl0.0001, \pl0.0067] on exp1 (p~=~0.043). Inverse-frequency weighting accounts for the observed macro-AUC gain at the all-codes level.

\paragraph{Augmentation source (flow matching vs.\ oversampling control)}\mbox{}\\
The minority-oversampling control reduces macro-AUC on every benchmark task at the 20~000-sample volume, by between 0.0149 and 0.0367, with the 90~\% paired CI excluding zero on all six tasks (Table~\ref{tab:ablations}). Because the 20~000 duplicates come from approximately 6~700 unique source rows, the rarest classes recur 40--100 times, the classifier overfits them, and test-fold AUC declines. Flow-matching balanced augmentation does not show this behaviour, since each generated sample shares its class labels with a real PTB-XL row but differs from it in waveform morphology. The paired difference \(\Delta_{\text{flow balanced}} - \Delta_{\text{oversampling control}}\) is positive and significant on every task, ranging from \pl0.0176 [\pl0.0143, \pl0.0214] on exp1.1.1 to \pl0.0359 [\pl0.0198, \pl0.0528] on exp3 (p~$\le$~0.001 in each case).

\subsection{Volume Scaling}\label{sec:volume}

\begin{figure}[t]
\centering
\includegraphics[width=\linewidth]{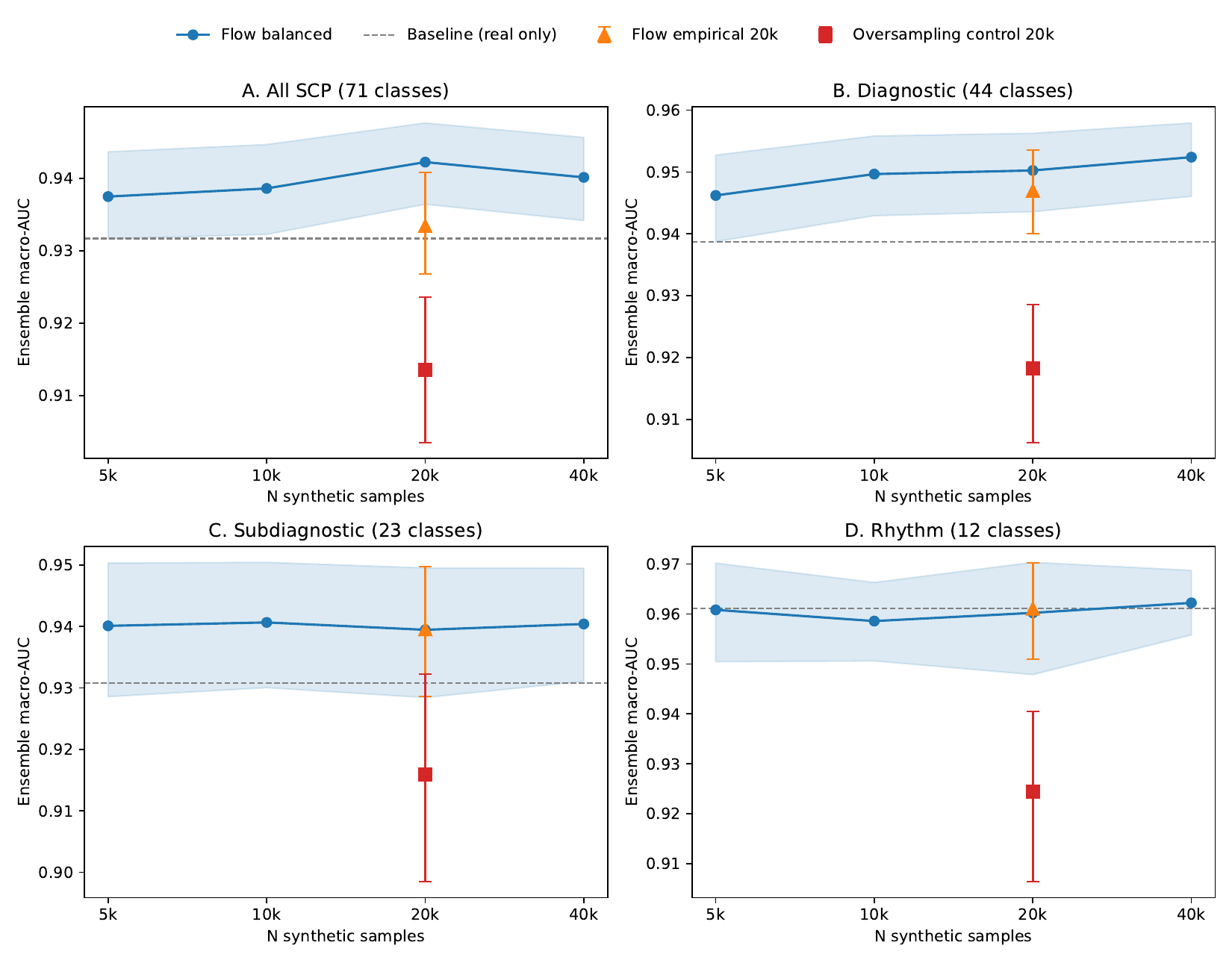}
\caption{Ensemble macro-AUC against the number of synthetic training samples. A~-- All SCP (exp0); B~-- Diagnostic (exp1); C~-- Subdiagnostic (exp1.1); D~-- Rhythm (exp3).}
\label{fig:volume}
\end{figure}

Figure~\ref{fig:volume} shows ensemble macro-AUC as a function of synthetic-sample count for four benchmark tasks. On panel B (diagnostic task) the gain is monotone over the range 5~000 to 40~000 samples, with \(\Delta = +0.0075\) at 5~000, \pl0.0109 at 10~000, \pl0.0115 at 20~000, and \pl0.0137 at 40~000, and with each 90~\% CI excluding zero. The curve has not reached a plateau at 40~000 samples, a volume equal to twice the real training-set size. On panel A (all-codes task) the gain increases from \pl0.0058 at 5~000 to \pl0.0105 at 20~000 and decreases to \pl0.0084 at 40~000. On panel C (subdiagnostic task) the gain is approximately constant across the whole range, remaining near \pl0.009 at every volume (each 90~\% CI excludes zero), so the benefit is already realised at the smallest volume. Panel D (rhythm task) shows no consistent trend at any volume; all four points lie within the dispersion band of the baseline. The empirical-distribution variant falls below the balanced curve in panels A and B, approaches it in panel C, and the oversampling control lies well below the baseline on every panel.

\section{Discussion}\label{sec:discussion}

As established in Section~\ref{sec:ablres}, the flow-matching-to-control gap (\pl0.018 to \pl0.036) is roughly three times the flow-matching-to-baseline gap on the diagnostic and all-codes tasks; because the control applies the same label rebalancing, this gap is attributable to signal source rather than to label distribution. The rhythm task shows an architecture-specific reduction under flow-matching augmentation: ResNet-1D gives \(\Delta = -0.0125\) [\mi0.0198, \mi0.0054], while the ensemble shows a small non-significant reduction of \mi0.0009. The empirical-distribution variant yields an ensemble result of comparable magnitude, so the suppression of sinus rhythm in the sampled label pool is not the sole explanation. An exploratory per-class analysis on the diagnostic task shows a positive but non-significant trend between class rarity and augmentation gain (Spearman r~=~0.29, p~=~0.09 for n~=~35 classes with at least five test-set positives).

Several limitations apply. The test set contains 2~198 records, which is adequate for macro-AUC estimation but yields wide per-class AUC confidence intervals for rare conditions. All experiments use a single generation seed, so the variance attributable to the stochastic generation process has not been quantified. Generation quality is not re-evaluated in the present paper; fidelity metrics for the same generator are reported in~\cite{bondar2026flowecg}. The study examines the effect of one generator family within the flow-matching paradigm and does not include a comparison against SSSD-ECG~\cite{alcaraz2023} or DiffECG~\cite{neifar2024}.

\section{Conclusions}\label{sec:conclusions}

Synthetic 12-lead ECG signals produced by a flow-matching generator are useful as additional training material for multi-label classifiers on PTB-XL when the conditioning labels are drawn with inverse-frequency weighting toward rare classes. The gains are statistically significant on the all-codes, diagnostic, and subdiagnostic tasks and absent on form and rhythm. Two ablations localise the effect: inverse-frequency label sampling is the dominant contributor at the all-codes level, while the contrast against a minority-oversampling control shows that the benefit depends on the morphological variation of newly synthesised signals rather than on label rebalancing alone. A volume-scaling analysis indicates that on the diagnostic task the gain has not reached a plateau at 40~000 synthetic samples, suggesting headroom for larger augmentation sets.

\end{document}